\documentclass[10pt,twocolumn,letterpaper]{article}
\usepackage[pagenumbers]{cvpr}

\usepackage{latexml}
\usepackage[T1]{fontenc}
\iflatexml\else
\usepackage{newunicodechar}
\newunicodechar{–}{\textendash}
\fi
\usepackage{array,placeins,multirow,colortbl}
\usepackage{algorithm,algpseudocode}
\definecolor{looprostablerow}{HTML}{EDEBF8}
\NewDocumentEnvironment{IEEEkeywords}{+b}{}{}

\usepackage{soul}
\sethlcolor{yellow}
\newif\ifshowrevisions
\showrevisionsfalse
\DeclareRobustCommand{\rev}[1]{\ifshowrevisions\hl{#1}\else#1\fi}
\AtBeginDocument{\pdfstringdefDisableCommands{\def\rev#1{#1}}}

\definecolor{cvprblue}{rgb}{0.21,0.49,0.74}
\usepackage[pagebackref,breaklinks,colorlinks,allcolors=cvprblue]{hyperref}
\def\confName{CVPR}
\def\confYear{2027}
\graphicspath{{figures/}}
\title{LoopROS: A Deployable Embodied Recursive Self-Improvement Framework Based on Logical and Physical Constraints}
\iflatexml
\usepackage{authblk}
\author[1,2,3]{Meilin Suo\textsuperscript{*}}
\author[1,2,3]{Jun Xie\textsuperscript{*}}
\author[1]{Junliang Zhang\textsuperscript{*}}
\author[3]{Huanxu Lin}
\author[3]{Yangguang Sun}
\author[4]{Zechen Bai}
\author[1,2]{XiaoGuang Ma\textsuperscript{\ensuremath{\dagger}}}
\affil[1]{Tianjin University}
\affil[2]{LoopMaster}
\affil[3]{Northeastern University}
\affil[4]{National University of Singapore}
\else
\author{
	Meilin Suo\textsuperscript{1,2,3,*}\quad
	Jun Xie\textsuperscript{1,2,3,*}\quad
	Junliang Zhang\textsuperscript{1,*}\quad
	Huanxu Lin\textsuperscript{3}\\
	Yangguang Sun\textsuperscript{3}\quad
	Zechen Bai\textsuperscript{4}\quad
	XiaoGuang Ma\textsuperscript{1,2,\ensuremath{\dagger}}\\[5pt]
	{\small\textsuperscript{1}Tianjin University\quad
		\textsuperscript{2}LoopMaster\quad
		\textsuperscript{3}Northeastern University\quad
		\textsuperscript{4}National University of Singapore}\\[3pt]
	{\small\textsuperscript{*}Equal contribution.\quad
		\textsuperscript{\ensuremath{\dagger}}Corresponding author: \href{mailto:coltlight@163.com}{\texttt{coltlight@163.com}}}
}
\fi

\begin{document}
\flushbottom
\maketitle
\iflatexml
\begin{center}
\small\textsuperscript{*}Equal contribution.\quad
\textsuperscript{\ensuremath{\dagger}}Corresponding author: \href{mailto:coltlight@163.com}{\texttt{coltlight@163.com}}
\end{center}
\fi
\begin{figure*}[!t]
\centering
\includegraphics[width=.86\linewidth]{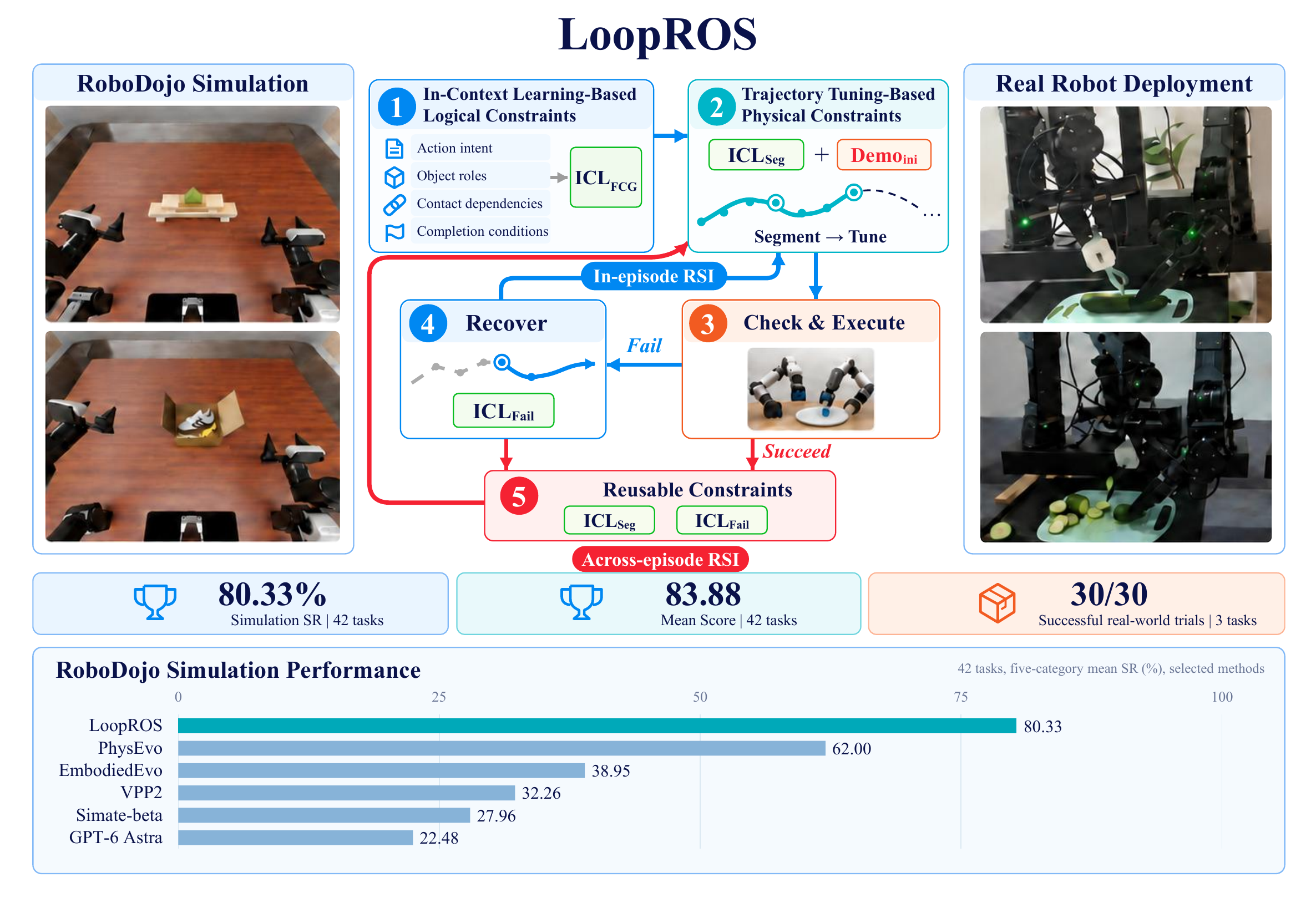}
\caption{LoopROS overview. \rev{In-context learning-based logical constraints and trajectory tuning-based physical constraints integrate in-episode adaptation (blue) with across-episode experience reuse (red). Across 42 tasks, the LoopROS achieves 80.33\% SR and 83.88 Score under five-category averaging, ranking No.1 in RoboDojo benchmark. }}
\label{fig:overview}
\end{figure*}

\begin{abstract}
Embodied recursive self-improvement (RSI) endows robots with the capacity to progressively refine manipulation skills through real-world physical interaction, representing a cornerstone toward general-purpose embodied intelligence. Yet existing embodied RSI frameworks largely remain simulation-bound: they fail to realize closed-loop RSI when transferred onto uncalibrated real-world robots. This paper presents LoopROS, a deployable RSI framework built upon a constraints-as-policy principle for embodied robot. With In-Context Learning-Based Logical Constraints, the LoopROS parses real-world demonstrations, to guide segment selection, outcome assessment, and experience reuse. With Segmentwise Trajectory Tuning (STT)-based physical constraints,  global trajectory editing error induced by accumulated disturbances during complex real-robot deployment can be greatly mitigated. The LoopROS achieves an 80.33\% success rate and a mean score of 83.88, \textbf{ranking No.~1 in RoboDojo benchmark}. To the best of our knowledge, the LoopROS also provides one of the earliest RSI demonstrations on real robots, elucidating its great potential as a backbone embodied RSI.

\end{abstract}
\iftoggle{cvprfinal}{%
\par\smallskip
\noindent\textbf{Project page:} \url{https://loopmaster.ai/loopros/?lang=en}
\par\smallskip
}{}
\begin{IEEEkeywords}
Recursive self-improvement, robot operating systems, in-context learning, logical constraints, physical constraints, segmentwise trajectory tuning.
\end{IEEEkeywords}

\section{Introduction}
Embodied recursive self-improvement (RSI) empowers robots to pursue endogenous performance gains via physical interactions in open and dynamic environments. Although foundation-model-driven agents render this prospect increasingly attainable, unconstrained deployment fails to yield intended performance and may exacerbate misalignment risks and discrepancies between digital and physical realms. In fact, the functional roles of constraints on RSI remain severely understudied, and multiple open challenges must be addressed in order for embodied RSI to be employed in real-world deployments.

\textbf{Challenge 1} Current RSI systems decouple in-episode reactive recovery from cross-episode recursive learning. Successful and failed embodied experiences are often processed separately or discarded, lacking a unified mechanism to feed both into the endogenous update of constraint-policy primitives. It remains unclear how to tightly merge instantaneous in-episode adaptation with long-run cross-episode self-revision within a single coherent RSI loop.

\textbf{Challenge 2} Existing logical constrains, including in-context learning(ICL), for embodied agents rely on fixed task specifications. There is no established mechanism whereby functionally logical constraints themselves regulate ICL across RSI loops. In fact, it is highly desirable to have constraints that not only restrict ongoing execution but also dynamically define the valid generalization boundary, which governs whether prior experience can be safely reused in future trials.

\textbf{Challenge 3} Physical constraints are typically predefined or adjusted globally. We lack an approach that grounds locally segmental updates of physical constraints in real-time visual feedback, such that locally corrective motion in the current episode can be naturally propagated to reshape future motion generation in the ongoing RSI process.

\textbf{Challenge 4} SOTA embodied methods frequently achieve strong benchmark performance in simulation but fail to transfer reliably onto uncalibrated robots. It remains an open question whether a constraints-as-policy RSI paradigm can consistently deliver satisfactory performance across diverse open-ended manipulation tasks on real robots, rather than overfitting simulated environments.

To address these intertwined challenges, we introduce LoopROS, a deployable RSI system built upon the constraints-as-policy principle. Within each interaction episode, in-context learning formalizes action preconditions, object-role semantics and contact-driven completion criteria to govern segment-wise motion selection, whereas visual feedback drives adaptive trajectory adjustment paired with kinematic and joint-space feasibility checks to support on-the-fly failure recovery. Across successive episodes, evidence accumulated from both successful and failed trials iteratively refines reusable logical rules, motion parameters and executable tool libraries. Our contributions are fourfold:
\begin{itemize}
    \item \textbf{A Constraint-Based RSI and Robotic Operating System (LoopROS)} is introduced to integrate logical and physical constraints with in-episode adaptation and recovery, and across-episode revision and reuse of both failure and success experience.

    \item \textbf{In-Context Learning-Based Logical Constraints} are constructed from real-world demonstrations, instructions, observations, and initial task guidance to connect task intent and object roles to stage preconditions and completion conditions, guide current decisions, and specify when retained corrections are applicable across episodes.

    \item \textbf{Segmentwise Trajectory Tuning-Based Physical Constraints} are applied through visual feedback-guided segmentwise motion adjustments and kinematic and joint-level checks during execution, to minimize the global trajectory editing error induced by accumulated disturbances during complex real-robot deployment.

    \item \textbf{No.1 RoboDojo Benchmark performance} is demonstrated by the LoopROS which achieves 83.88 mean Score and 80.33\% success rate across 42 tasks, the highest among all compared methods. Furthermore, the LoopROS provides \textbf{one of the earliest demonstrations of deployable RSI} across various real-world robotic tasks.
\end{itemize}

\begin{figure*}[!t]
\centering
\includegraphics[width=.94\textwidth]{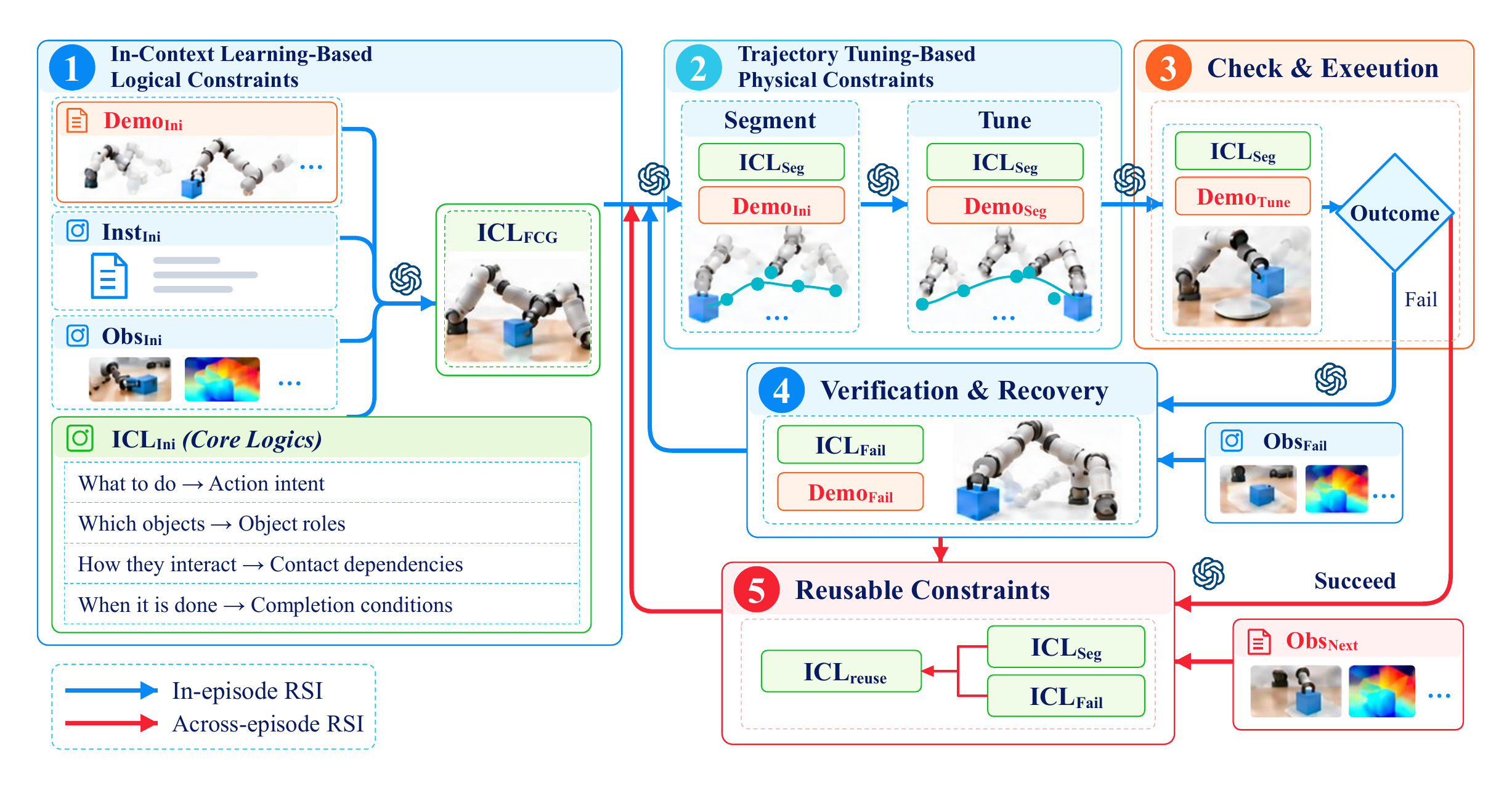}
\caption{Detailed Framework of the LoopROS. In-context learning constructs logical constraints, while Segmentwise Trajectory Tuning (STT) adapts motion under physical feasibility checks. Blue and red paths denote in-episode adaptation and across-episode reuse of success and failure experience, respectively. Green and orange elements denote logical and physical constraints. OpenAI symbols indicate agent-mediated processing.}
\label{fig:framework}
\end{figure*}

\begingroup
\setlength{\parskip}{0pt}
\section{Related Work}
\label{sec:related}
\subsection{Embodied Recursive Self-Improvement}
Recursive self-improvement (RSI) enables embodied robots to refine manipulation skills through physical trial-and-error~\cite{aspire,roborsi}.
REFLECT and Reflexion use interaction feedback for failure correction~\cite{reflect,reflexion}, while RHO, PhysEvo, and ASPIRE develop reusable programs or skills~\cite{rho,tian2026,aspire}.
Recent approaches structure retained experience in different ways: RoboRSI attributes failures within skill hierarchies and validates revisions~\cite{roborsi}; Embodied Turing Machines maintain stateful control libraries~\cite{etm}; and EmbodiedEvo distills feedback into reusable skills and diagnostic lessons~\cite{embodiedevo}.
Complementing these RSI methods, Robo-Harness K1 exposes depth, visual anchors, and grasp hypotheses as perception tools for robot-use agents~\cite{roboharnessk1}.
Deployable RSI must connect these advances to reliable physical execution, reducing repeated manual recalibration while determining when accumulated corrections remain applicable.
A central challenge is to link in-episode failure recovery with cross-episode knowledge consolidation.
\par\endgroup

\subsection{Logical Reasoning and In-Context Learning in Robotics}
In-context learning grants robot agents semantic reasoning over demonstrations, language instructions and visual inputs~\cite{robodawn,roboicl}.
Code as Policies generates executable control programs~\cite{liang2022}, Keypoint Action Tokens support demonstration-based imitation~\cite{kat}, and ReKep specifies relational keypoint constraints~\cite{rekep}.
Systems such as RoboICL support inference-time task parsing but rely on static task specifications~\cite{roboicl}.
They lack explicit operational rules to define valid boundaries for reusing past experience under changing physical conditions. In fact, logical constraints are treated as fixed prompts instead of evolvable primitives for ongoing RSI cycles, leading to risky mis-application of old corrections.

\subsection{Robot Trajectory Adaptation for Real-World Manipulation}
Trajectory adaptation underpins demonstration-based robotic manipulation. Classical methods including DMP and DITTO perform motion retargeting but favour global adjustments instead of fine-grained vision-driven segment-level edits~\cite{ijspeert2013,calinon2016,ditto}.
Most trajectory-adaptation modules operate in isolation and are not integrated within an end-to-end RSI workflow. Real-world perturbations accumulate and trigger cascading execution errors, an issue also observed for vision-language-action policies deployed on real robot~\cite{openvla}.

\section{Methodology}
\label{sec:method}

\subsection{In-Context Learning-Based Logical Constraints (ICL-LC)}
\label{sec:fcicl}
Initial instructions define task objectives, initial demonstrations supply stage-wise motion structure, and initial observations provide visual, calibration and proprioceptive inputs. $\mathrm{ICL}_{\mathrm{Ini}}$ encapsulates task-relevant knowledge, pre-existing skill rules, and core semantic logic. $\mathrm{ICL}_{\mathrm{FCG}}$ assembles these inputs together with applicable archived experience via:
\begin{equation}
\mathrm{ICL}_{\mathrm{FCG},j}
=\mathcal F\big(D_{\mathrm{Ini}},u_j,o_{j,0},\mathrm{ICL}_{\mathrm{Ini}},\mathrm{ICL}_{\mathrm{Reuse},j}\big).
\label{eq:next-context}
\end{equation}
Here, $\mathcal{F}$ represents agent-mediated context composition rather than a separately trained constraint extractor. The resulting LCs formalize task intent, object roles, action preconditions, contact dependencies and completion criteria.

For each episode, the agent builds segment-level context $\mathrm{ICL}_{\mathrm{Seg}, j, k}$, which binds reference motion to its semantic intent, entry preconditions, tunable parameters and expected execution outcome. This context underpins two key judgements: which motion modifications preserve task objectives, and under what conditions past corrective experience can be safely reused. Taking object placement as an example, supporting contact must be established before gripper release and maintained afterwards, and issuing a gripper-open command alone cannot count as success. These logical relations remain invariant even when motion geometry or timing parameters change.

\begin{figure}[!t]
\centering
\includegraphics[width=\linewidth]{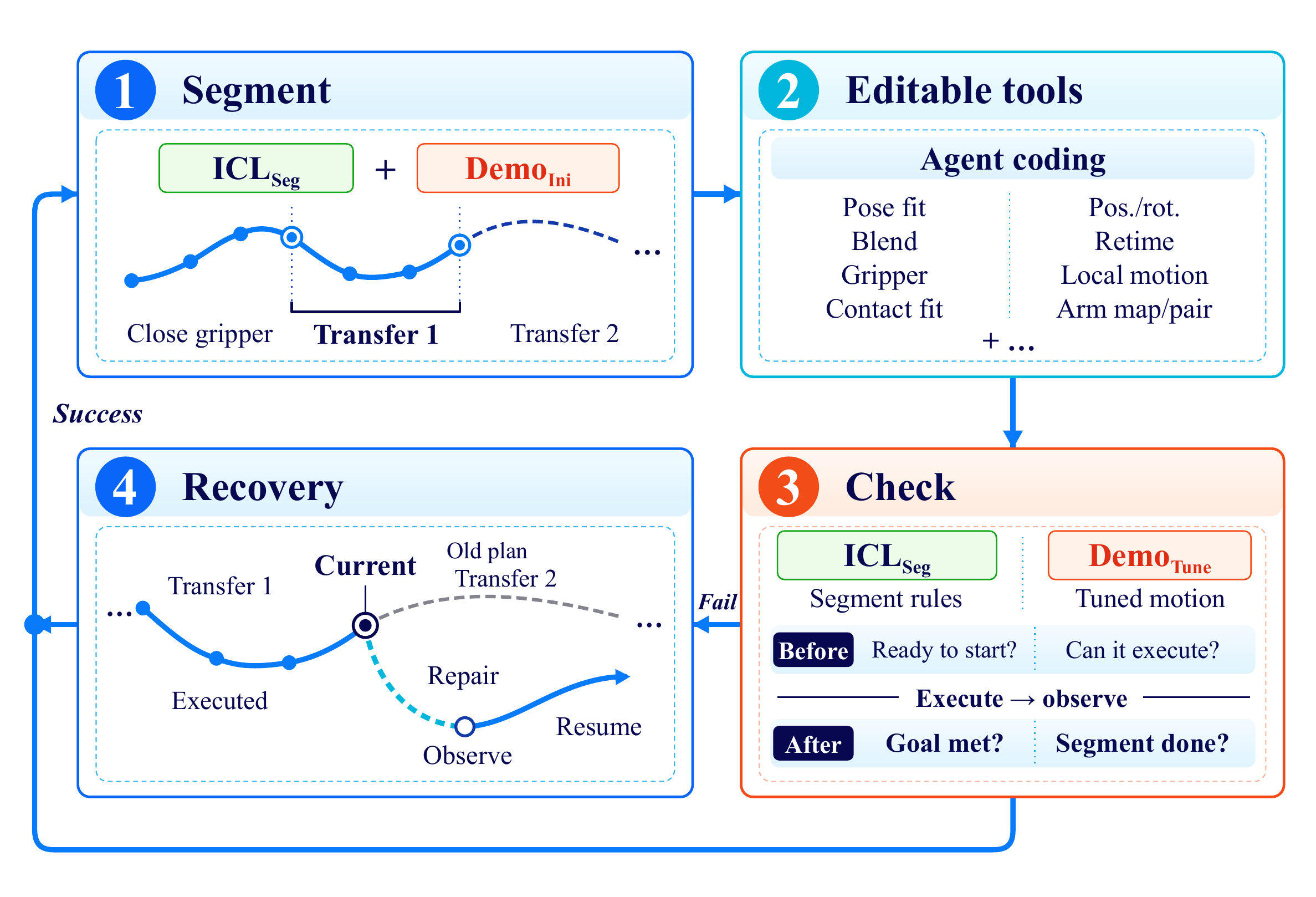}
\caption{Illustration of segmentwise trajectory tuning and recovery. Numerical tools adapt reference motion, with pre-execution checks on logical preconditions and physical feasibility. Post-execution observations and receipts guide completion assessment, progression, or recovery from the current state.}
\label{fig:rsi_detail}
\end{figure}

\subsection{Segmentwise Trajectory Tuning-Based Physical Constraints(STT-PC)}
\label{sec:in_episode}
\label{sec:refinement}
\noindent\textbf{Segmentwise Trajectory Tuning (STT).}
Reference demonstrations contain explicit motion-stage priors including approach, grasp, transport, placement and release. Guided by logical constraints, live observations and task progress, the agent selects the next motion interval and may subdivide segments for critical physical interactions. STT decouples high-level agent adaptation decisions from low-level numerical motion construction:
\begin{equation}
\begin{aligned}
\theta_{j,k}&=\mathcal A\big(\mathrm{ICL}_{\mathrm{Seg},j,k},o_{j,t},\tau^D_k,\mathcal H_j\big),\\
\hat\tau_{j,k}&=\mathcal T\big(\tau^D_k;\theta_{j,k}\big).
\end{aligned}
\label{eq:adaptation}
\end{equation}
In these expressions, $\tau_{k}^{D}$ is the reference segment, $\mathcal{H}_{j}$ collects available constraints, parameters and tool sets, and $\theta_{j, k}$ encodes selected adjustment strategies. The agent chooses adaptation logic, while numerical tools perform pose transformation, interpolation, temporal resampling, inverse kinematics and command generation. Stage-specific transforms spatially relocate reference trajectories, while local edits refine approach, transport, contact or release behaviours. Interpolation connects adjusted segments to the measured robot state. Accordingly, the agent modifies demonstrated motion structure instead of directly predicting individual joint commands.

\noindent\textbf{Checks and execution.}
\label{sec:verification}
Before execution, the agent assesses logical preconditions, and the robot adapter validates action-data integrity as well as remaining execution budget. End-effector targets require valid inverse-kinematics solutions, and each low-level command is checked against real-time joint readings to enforce joint limits and bounded per-step joint displacement. Rejected commands may undergo local repair or subdivision, with regenerated commands subjected to identical validation. Execution halts once no feasible candidate remains. Visual feedback revises candidate trajectories without relaxing physical thresholds, these checks enforce concrete feasibility conditions.

\noindent\textbf{Verification and recovery.}
Fresh observations and execution receipts enable evaluation against expected segment-level relations (Fig.~\ref{fig:rsi_detail}). Verified completion permits progression onward, insufficient evidence triggers additional observation, and detected deviation activates recovery workflows. Recovery preserves the physical environment and completed actions, constructs failure-specific context $\mathrm{ICL}_{\mathrm{Fail} , j}$, and applies local corrections such as relocalization, retraction, re-approach or re-grasping. Subsequent motions are retuned and validated subject to the residual execution budget.

\subsection{Across-Episode Revision and Reuse}
\label{sec:across_episode}
\label{sec:harness}
\label{sec:experience}
The across-episode loop converts execution evidence into persistent external resources that condition future interaction. Upon successful episode termination, the agent consolidates segment context, accumulated failure-recovery context and trial evidence $E_{j}$, and updates the resource repository:
\begin{table*}[!t]
\caption{\rev{RoboDojo simulation comparison. All with 42 tasks, except for one with 10 tasks.}}
\label{tab:main_tasks}
\centering\small
\setlength{\tabcolsep}{4.5pt}
\begin{tabular}{llrrrrrrr}
\toprule
Type & Method & Score & SR (\%) & Gen. & Prec. & Long-H. & Mem. & Open \\
\midrule
\multirow{4}{*}{Agent} & EmbodiedEvo~\cite{embodiedevo} & 45.08 & 38.95 & 35.22 & 25.15 & 33.83 & 79.40 & 51.81 \\
 & PhysEvo~\cite{tian2026} & 68.14 & 62.00 & 51.08 & 50.38 & 56.38 & 100.00 & 82.88 \\
 & GPT-6 Astra~\cite{robodojo_leaderboard} & 28.97 & 22.48 & 33.36 & 12.65 & 21.45 & 43.04 & 34.36 \\
 & GPT-6 Astra + $\pi_{0.5}$ (10 tasks)~\cite{gpt_as_policy_results} & 62.60 & 48.00 & -- & -- & -- & -- & -- \\
\midrule
\multirow{4}{*}{VLA} & Simate-beta~\cite{robodojo_leaderboard} & 33.95 & 27.96 & 35.09 & 34.35 & 57.84 & 33.33 & 9.12 \\
 & Galaxea G0.5~\cite{galaxea05} & 20.23 & 14.88 & 18.46 & 28.25 & 44.12 & 8.61 & 1.73 \\
 & Xiaomi-Robotics-1~\cite{xiaomi1} & 20.07 & 13.93 & 23.55 & 26.69 & 38.39 & 7.81 & 3.94 \\
 & $\pi_{0.5}$~\cite{pi05} & 11.44 & 6.93 & 13.38 & 12.40 & 23.54 & 5.89 & 1.98 \\
\midrule
\multirow{2}{*}{WAM} & VPP2~\cite{vpp2} & 39.26 & 32.26 & 36.39 & 43.03 & 56.28 & 56.01 & 4.61 \\
 & OpenWAM-$\alpha$~\cite{openwam} & 17.18 & 11.92 & 20.71 & 18.45 & 34.93 & 10.41 & 1.41 \\
\midrule
\rowcolor{looprostablerow}
\textbf{Ours} & \textbf{LoopROS} & \textbf{83.88} & \textbf{80.33} & \textbf{66.38} & \textbf{95.75} & \textbf{89.25} & \textbf{95.00} & \textbf{73.00} \\
\bottomrule
\end{tabular}

\par\smallskip
\raggedright\footnotesize EmbodiedEvo (Einsia.AI), GPT-6 Astra (RoboDojo Team), and VLA/WAM results are from the public leaderboard\cite{robodojo_leaderboard}; PhysEvo is from its full-suite evaluation\cite{tian2026}. 
\end{table*}

\begin{equation}
\begin{aligned}
\mathrm{ICL}_{\mathrm{Reuse},j+1}
&=\mathcal R\big(\mathrm{ICL}_{\mathrm{Seg},j},\mathrm{ICL}_{\mathrm{Fail},j},E_j\big),\\
\mathcal H_{j+1}
&=\mathcal U\big(\mathcal H_j,E_j,\mathrm{ICL}_{\mathrm{Reuse},j+1}\big).
\end{aligned}
\label{eq:context-consolidation}
\end{equation}
Here, $\mathcal{R}$ performs evidence-based experience consolidation, and $\mathcal{U}$ governs updates to external executable resources. Revisions can alter logical applicability rules, gripper configurations, transport timing or executable tool routines.

$\mathrm{ICL}_{\mathrm{Reuse}}$ stores versioned constraints, parameterized motion settings, executable tools alongside supporting observations, action records, execution receipts and trial outcomes. In subsequent episodes, Equation~\eqref{eq:next-context} combines incoming task evidence with applicable archived corrections. Relevant prior demonstrations may be reused, while real-world observations determine whether old constraints and adjustments still apply. Logical rules define experience applicability, and physical checks re-validate motion executability within new scene conditions.
\flushbottom
\section{Experiments and Discussion}
\label{sec:experiments}

\subsection{Experimental Setup and Simulation Results}

Table~\ref{tab:main_tasks} compares the LoopROS with Agent, VLA, and WAM methods. All results follow the same RoboDojo evaluation configurations~\cite{robodojo_leaderboard,tian2026}. 

The LoopROS ranks No.~1 on both metrics among all full-suite methods, achieving 83.88 Score and 80.33\% SR.
It also leads in generalization, precision, and long-horizon manipulation, with Scores of 66.38, 95.75, and 89.25, respectively.
It is not surprising that the LoopROS obtains remarkable improvements over learning based VLA and WAM, attributing to the strong spatial and logical reasoning abilities of GPT-6 Astra. When comparing with the Agent-driven group, it also exceeds the strongest full-suite agent baseline, PhysEvo, by 15.74 Score points and 18.33 percentage points in SR.
These gains stem from two complementary mechanisms. In-Context Learning-Based Logical Constraints(ICL-LC) convert the sensory observations and operational experience embedded in physical demonstrations into actionable task guidance, while Segmentwise Trajectory Tuning (STT)-based physical constraints remove the overall motion mismatch that would otherwise emerge as execution disturbances compound on real robots.

\iflatexml
\begin{figure}[t]
\centering
\includegraphics[width=.90\linewidth]{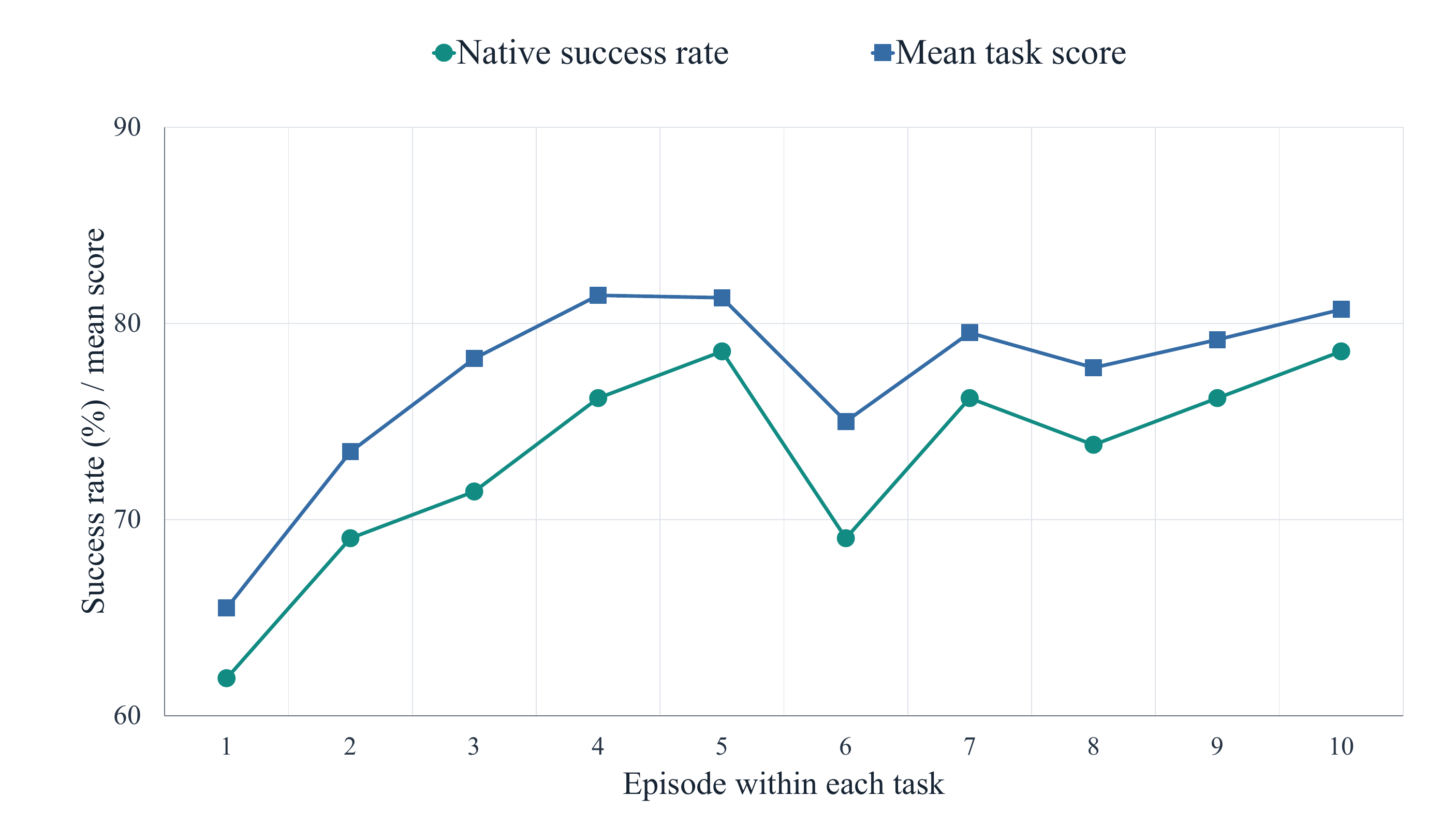}
\caption{\rev{Across-episode performance on 42 RoboDojo tasks. } }
\label{fig:across_episode_trend}
\end{figure}
\else
\newsavebox{\acrossepisodefigurebox}
\begin{lrbox}{\acrossepisodefigurebox}
\begin{minipage}{\columnwidth}
\captionsetup{type=figure,skip=2pt}
\vspace*{-8pt}
\centering
\includegraphics[width=.90\linewidth]{fig5_across_episode.pdf}
\caption{\rev{Across-episode performance on 42 RoboDojo tasks. } }
\label{fig:across_episode_trend}
\end{minipage}
\end{lrbox}
\fi

\begin{figure*}[!t]
\centering
\includegraphics[width=.82\textwidth]{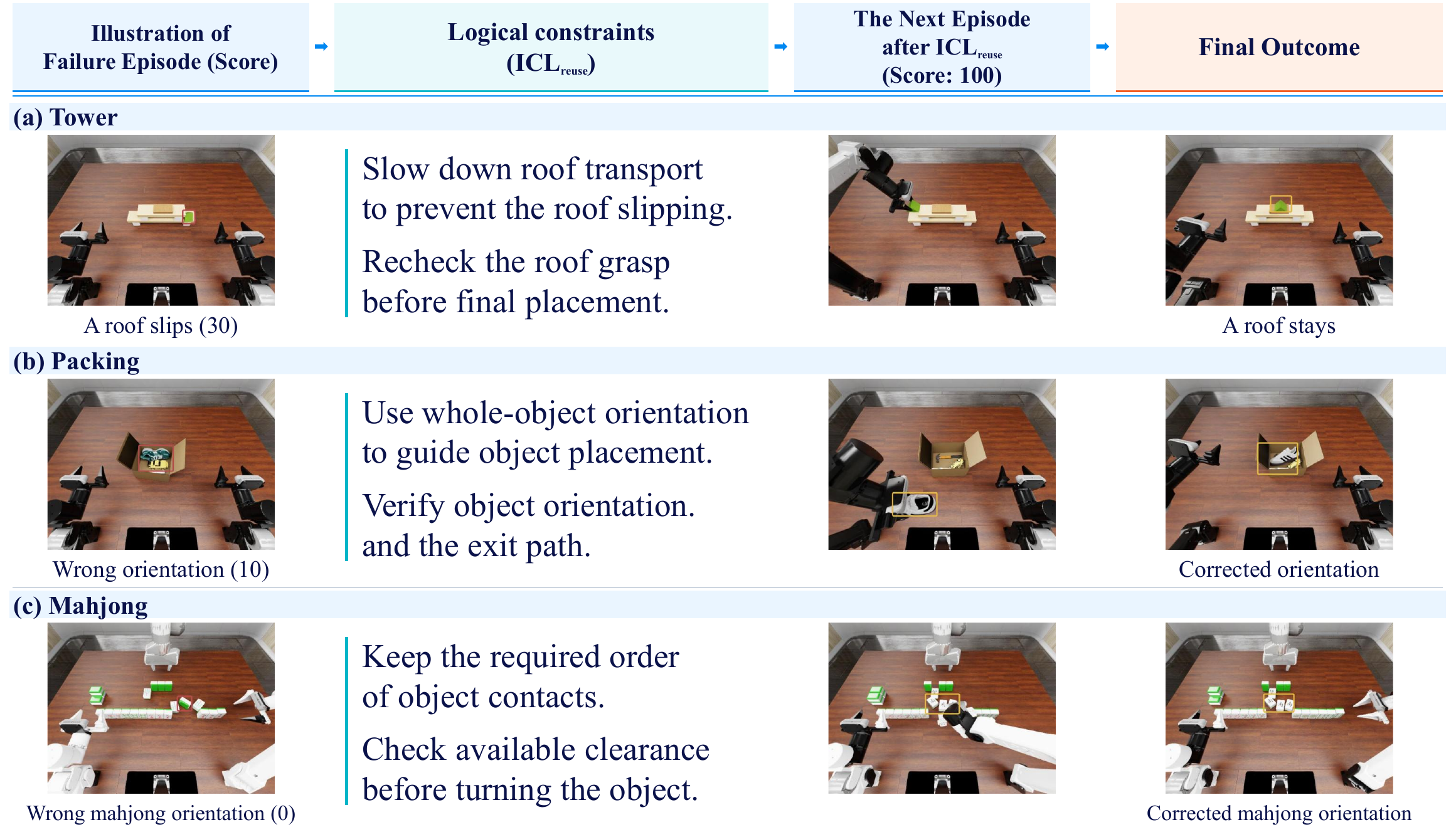}
\caption{\rev{Across episodes RSI in three representative tasks.}}
\label{fig:rsi}
\end{figure*}

\begin{table*}[!tbp]
\caption{Ablation study on a separate ten-task subset.}
\label{tab:ablation}
\centering\fontsize{8}{9.5}\selectfont
\setlength{\tabcolsep}{4.5pt}
\begin{tabular*}{.82\textwidth}{@{\extracolsep{\fill}}l*{8}{c}@{}}
\toprule
&\multicolumn{2}{c}{Full LoopROS}&\multicolumn{2}{c}{w/o ICL-LC}&\multicolumn{2}{c}{w/o STT-PC}&\multicolumn{2}{c}{\shortstack{w/o ICL-LC\\and STT-PC}}\\
\cmidrule(lr){2-3}\cmidrule(lr){4-5}\cmidrule(lr){6-7}\cmidrule(lr){8-9}
ICL-LC &\multicolumn{2}{c}{$\checkmark$}&\multicolumn{2}{c}{$\times$}&\multicolumn{2}{c}{$\checkmark$}&\multicolumn{2}{c}{$\times$}\\
STT-PC &\multicolumn{2}{c}{$\checkmark$}&\multicolumn{2}{c}{$\checkmark$}&\multicolumn{2}{c}{$\times$}&\multicolumn{2}{c}{$\times$}\\
\midrule
Task&SR (\%)&Score&SR (\%)&Score&SR (\%)&Score&SR (\%)&Score\\
\midrule
Organize table &60&87.50&0&45.00&0&40.00&0&50.00\\
Language sorting &100&100.00&90&91.00&20&26.00&0&0.00\\
Imitate sequence &80&90.00&30&48.00&40&50.00&0&11.00\\
Arrange digits &100&100.00&60&74.00&80&86.00&20&44.00\\
Pack objects &30&48.50&0&24.00&0&8.00&0&5.00\\
Object sorting &100&100.00&80&88.00&20&41.50&30&45.50\\
Build tower &90&93.00&80&81.00&70&77.00&0&1.11\\
Mahjong kong &90&90.00&70&70.00&70&70.00&40&40.00\\
Fold clothes &90&92.00&80&84.00&40&48.00&20&31.11\\
Bottle disposal &90&94.00&70&80.50&30&56.50&0&25.56\\
\midrule
Overall &\textbf{83}&\textbf{89.50}&56&68.55&37&50.30&11&26.52\\
\bottomrule
\end{tabular*}

\end{table*}

\begin{figure*}[!tbp]
\centering
\includegraphics[width=.92\textwidth]{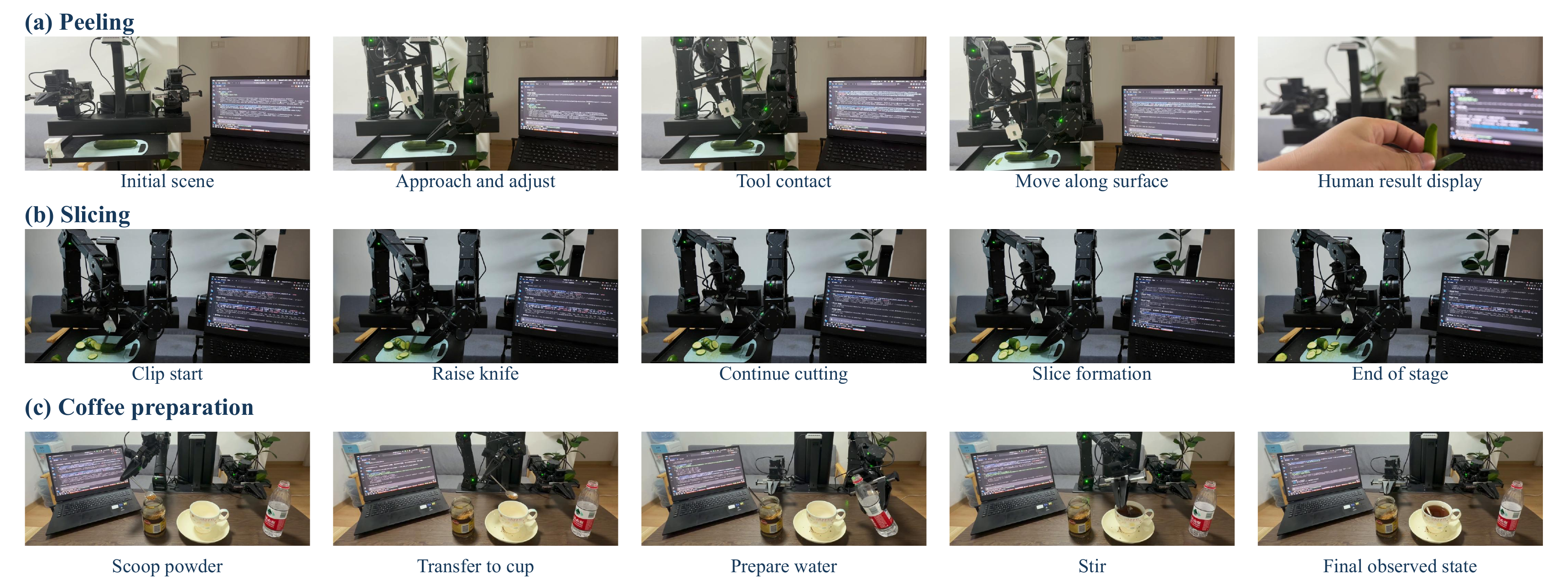}
\caption{Illustration of the LoopROS  in three real robot tasks. Peeling shows bimanual holding and tool contact. Slicing shows holding and knife advancement, with already present at the selected clip's start. Coffee preparation covers scooping, cup transfer, water preparation, stirring, and the final observed state.}
\label{fig:hardware}

\end{figure*}

\begin{figure}[!t]
\centering
\captionsetup{skip=3pt}
\includegraphics[width=\linewidth]{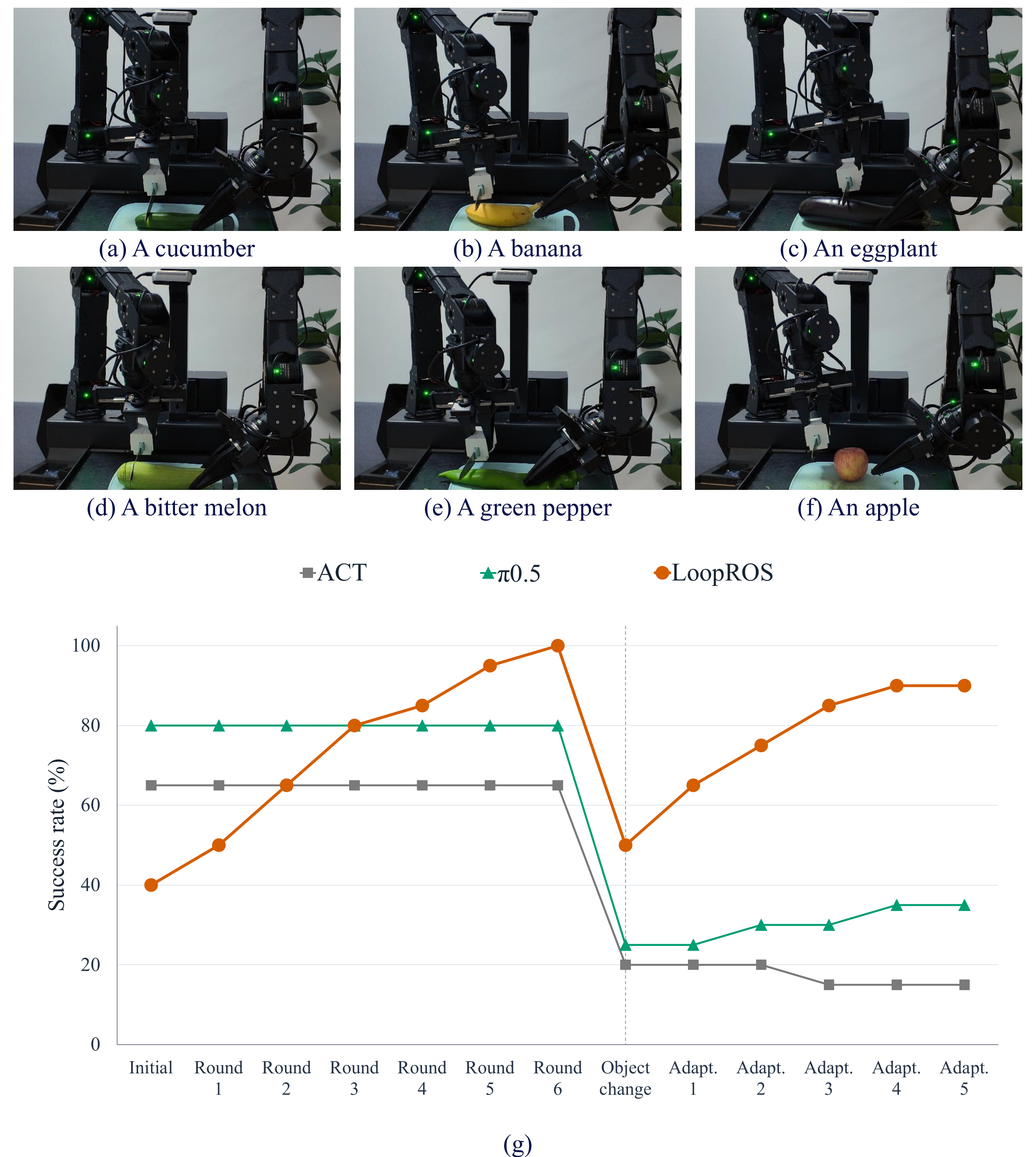}
\caption{Target switching and adaptation on the real robot. (a)--(f) Bimanual manipulation of six target objects. (g) Success rate before and after an object change. Each round comprises 20 episodes.}
\label{fig:object_change_merged}
\label{fig:object_change_examples}
\label{fig:object_change_rsi}
\end{figure}

\subsection{Across-Episode RSI}
Figures~\ref{fig:across_episode_trend} and~\ref{fig:rsi} illustrate how the LoopROS achieves progressive improvement across episodes via across-episodic RSI. Across the 42 RoboDojo tasks, SR rises from 61.90\% in the first episode to 78.57\% in the tenth episode, while the average score increases from 65.48 to 80.71 (Fig.~\ref{fig:across_episode_trend}). Figure~\ref{fig:rsi} presents three representative case studies of this process. For tower assembly, slower transportation and additional grasp checks prevent the roof block from sliding, boosting the score from 30 to 100 in the subsequent episode. For packing, holistic reasoning over object orientation together with validation of orientation and exit paths corrects misaligned placements, lifting the score from 10 to 100. For mahjong manipulation, preserving the required contact sequence and checking clearance before object flipping resolves orientation failures in mahjong tile placement, raising the score from 0 to 100.

\iflatexml\else\par\noindent\usebox{\acrossepisodefigurebox}\par\fi
Specifically, upon successful episode execution, the LoopROS consolidates task context, failure-recovery evidence, and validated outcomes into reusable logical constraints denoted as $\mathrm{ICL}_{\mathrm{Reuse}}$. In subsequent episodes, the ICL-LC combines relevant archived experience with current task instruction and observations to establish action preconditions, guide motion adaptation, and assess completion status. For instance, the tower-assembly experience is distilled into contextual guidance that reduces transport velocity and verifies grasp stability prior to placement, such that corrections discovered in one episode shape action selection in the next. An applicability check determines whether these retained rules remain valid under current scene conditions, while new observations enable further refinement. Through this mechanism, execution experience is converted into persistent task guidelines that facilitate cross-episode RSI without updating the base model weights.

\subsection{Ablations Study}
Table~\ref{tab:ablation} is an ablation study on in-context learning-based logical constraints (ICL-LC) and segmentwise trajectory-based physical constraints (STT-PC).

\textbf{Baseline: w/o ICL-LC and STT-PC.} The baseline achieves 11\% SR and 26.52 Score. The low performance indicates that a RSI framework itself, even driven by top foundation model, is insufficient to give reliable execution, when the ICL-LC and the STT-PC are both absent.

\textbf{w/o STT-PC.} Adding the ICL-LC raises SR to 37\% and Score to 50.30, 2.36 and 0.90 times higher over the baseline, respectively. The ICL-LC derive actionable task requirements from the sensory cues and operational details recorded in physical demonstrations. These govern action choices and success judgments within an episode and establish the circumstances under which previous corrections can transfer to later trials.

\textbf{w/o ICL-LC.} Adding the STT-PC directly to the baseline yields 56\% SR and 68.55 Score, 4.09 and 1.58 times higher over respective baseline. The STT-PC compensate for execution perturbations before their effects propagate through successive movements, thereby reducing the discrepancy between the intended trajectory and the motion ultimately performed. The STT-PC produce larger gains over the ICL-LC because accumulated motion errors can prevent task completion even when action selection is logically correct. The STT-PC directly remove these physical obstacles to successful execution, whereas the ICL-LC alone cannot correct the underlying motion deviations.

\textbf{Full LoopROS.} Full LoopROS reaches 83\% SR and 89.50 Score, 6.55 times better over the baseline SR and 2.37 times higher over the baseline Score. Full LoopROS achieves the highest SR and Score among the four configurations on every task, attributing to the fact that the two modules integrate knowledge obtained from demonstrated interactions with control over errors arising during execution. The ICL-LC establish what an appropriate action should accomplish and when experience can transfer, while the STT-PC counter the accumulated motion deviations that can prevent that action from succeeding. Retaining both forms of correction allows later episodes to benefit from improved task guidance and more reliable motion execution.

\subsection{Real-Robot Evaluation}
Deployable RSI is difficult to realize for robotic manipulation because task reasoning and physical execution must improve simultaneously under changing real-world conditions. Object variation can invalidate previously useful action rules, while sensing errors, contact uncertainty, and accumulated motion disturbances can undermine otherwise correct plans.

\begingroup
\setlength{\textfloatsep}{8pt plus 2pt minus 2pt}

The LoopROS addresses these requirements through ICL-LC and STT-PC. The logical constraints interpret multimodal sensory evidence, including joint motor torque measurements and force-control information, together with operational details from physical demonstrations to specify object roles, action preconditions, and completion criteria. While the physical constraints counter motion deviations caused by accumulated execution disturbances, with visual feedback guiding trajectory corrections under kinematic and joint-level checks. Together, these constraints integrate demonstration-grounded task reasoning with reliable real-robot execution. The LoopROS achieves 10/10 successful trials in each of bimanual peeling, slicing, and coffee preparation, totaling 30 successful trials (Fig.~\ref{fig:hardware}), all using our home-made HEI-Rebot-Lift. Separate target-switching tests cover six objects (Fig.~\ref{fig:object_change_merged}(a)--(f)). Each round comprises 20 episodes. Following object replacement, Fig.~\ref{fig:object_change_merged}(g) shows the LoopROS recovering from 50.00 to 90.00 SR after five adaptation rounds, whereas ACT and $\pi_{0.5}$ do not regain their pre-change SR within the observed rounds. These results demonstrate how the LoopROS works on making RSI deployable on our home-made robots. As far as we know, this is one of the first real-robot demonstrations of embodied RSI.

\endgroup

\section{Conclusion and Outlook}
This work demonstrates that integrating ICL-derived logical constraints with STT-based physical constraints forms a robust principle for embodied RSI. By fusing in-episode failure recovery with cross-episode knowledge consolidation, The LoopROS integrates semantic task reasoning with geometric motion adaptation and accumulates reusable operational knowledge through both successful and failed experiences. Although performance may oscillate as environmental conditions shift, this constraint-as-policy design enables reliable skill adaptation under object perturbations and outperforms both prevailing agent paradigms and learning-based methods across simulation and physical manipulation tests. Future work will seek to reduce inference latency through hierarchical knowledge distillation, refine contact-aware physical validation, and extend the framework to richer open-world tasks, offering a practical path toward robotic RSI that learns safely from unscripted real-world experience.

\par\label{paper:body_end}

\clearpage
{
    \small
    \bibliographystyle{ieeenat_fullname_unsrt}
    \bibliography{references}
}
\clearpage
\section*{Supplementary Material}
\appendix
\setcounter{equation}{0}
\renewcommand{\theequation}{A\arabic{equation}}
\section{Complete Algorithm and Implementation Details}
\label{sec:supp_method}
This section expands the workflow in Sec.~\ref{sec:method}. LoopROS uses an agent to interpret task evidence and select adjustments, numerical tools to construct motion, and a robot adapter to check and execute commands. Both recursive loops revise external context and execution resources while foundation-model weights remain fixed. RoboDojo provides simulation environments, demonstrations, and native final evaluation; it is not a component of the proposed algorithm.

\subsection{Complete Two-Loop Algorithm}
\label{sec:supp_algorithm}
Algorithm~\ref{alg:dual-loop} follows the complete episode lifecycle. The inner loop selects, tunes, checks, and assesses a reference interval, retaining the current environment state during recovery. The outer loop consolidates supported corrections into resources that can condition a subsequent episode. The evidence record includes unsuccessful attempts as well as successful executions. The success-to-reuse branch describes the main consolidation path; retaining a terminal failure for analysis does not establish that it produced an effective reusable correction.

\begin{algorithm}[!t]
\caption{LoopROS with \rev{logical and physical constraints}}
\label{alg:dual-loop}
\small
\begin{algorithmic}[1]
\Require Reference $D_{\mathrm{Ini}}$, \rev{logical constraints} $\mathrm{ICL}_{\mathrm{Ini}}$, external resources $\mathcal H$
\For{each episode $j$}
\State Acquire instruction $u_j$ and observation $o_{j,0}$
\State \rev{Use in-context learning to construct} $\mathrm{ICL}_{\mathrm{FCG},j}$ \rev{from current inputs and applicable experience}
\State Initialize evidence $E_j$ and failure context $\mathrm{ICL}_{\mathrm{Fail},j}$
\While{task unfinished and execution can continue}
\State Select a reference interval and \rev{logical constraints in} segment context $\mathrm{ICL}_{\mathrm{Seg},j,k}$
\State Tune motion \rev{under physical constraints} using observations and numerical tools
\State Check \rev{logical preconditions, data validity, and requested budget}
\If{candidate rejected}
\State Adjust or observe; stop if continuation is infeasible
\Else
\State \rev{Execute with per-command physical checks; repair or stop if a command is inadmissible}
\State Acquire observations and receipt; append evidence
\State \rev{Update remaining budget from actual executed steps}
\If{\rev{logical completion conditions are supported}}
\State Advance to the next interval
\ElsIf{a deviation is observed}
\State Update failure context; \rev{reassess constraints and} repair from current state
\Else
\State Acquire additional observations
\EndIf
\EndIf
\EndWhile
\State Record final external outcome and retain evidence
\If{task completed successfully}
\State Consolidate \rev{constraints from} operation and failure contexts with evidence
\State Version \rev{reusable logical constraints, motion parameters, and tools}
\EndIf
\State Retain failures for analysis and trace subsequent adoption
\EndFor
\end{algorithmic}
\end{algorithm}

\subsection{Inputs and Logical-Constraint Context}
\label{sec:supp_context}
An episode receives a reference demonstration $D_{\mathrm{Ini}}$, instruction $u_j$, initial observation $o_{j,0}$, and initial guidance $\mathrm{ICL}_{\mathrm{Ini}}$. Observations comprise the visual, calibration, and proprioceptive information permitted by the task. Initial guidance contains task definitions, manipulation knowledge, and existing skill rules. Applicable retained experience supplies additional conditions and corrections. Equation~\eqref{eq:next-context} combines these sources through agent-mediated in-context learning, rather than a separately trained constraint extractor.

For a selected reference interval, the information represented in $\mathrm{ICL}_{\mathrm{Seg},j,k}$ can be written as
\begin{equation}
\mathcal B_{j,k}=(\tau^D_k,I_k,P_k,\Theta_k,Q_k),
\label{eq:supp_segment_context}
\end{equation}
where $\tau^D_k$ is the demonstrated motion, $I_k$ its intent, $P_k$ its entry preconditions, $\Theta_k$ its adjustable parameters, and $Q_k$ its expected post-execution relation. This notation describes information used by the agent, not a mandatory serialized schema or a learned symbolic representation. Preconditions establish readiness; intent and expected relations constrain which geometric or temporal changes preserve the task goal.

For placement, the destination and intended support relation must remain consistent when the reference pose changes. Support should be established before release, and the object should remain supported after separating from the gripper. A completed opening command alone therefore does not establish placement success. The same distinction applies to retained corrections: a previously useful release or transport setting is relevant only when its task and scene conditions apply.

\subsection{Reference Selection and Numerical Motion Construction}
\label{sec:supp_motion}
Reference motion uses explicit stage priors, including approach, grasp, transport, placement, and release; task configurations may provide stage boundaries. The agent selects an interval from current observations, task progress, and logical constraints, and may subdivide critical interactions. This procedure combines supplied structure with online selection. It does not assume general automatic stage discovery or optimal demonstration retrieval.

In Eq.~\eqref{eq:adaptation}, the agent-level operation $\mathcal A$ chooses a strategy and parameters, while $\mathcal T$ constructs the candidate trajectory numerically. Available operations include geometric estimation, position and orientation adjustment, interpolation, temporal resampling, gripper settings, local motions, inverse kinematics, and joint-command generation. Task-specific contact and arm-coordination routines are used only when supported by the available tools and adapter. The agent does not directly predict every joint command.

For spatial relocation, a stage-specific rigid transform maps a reference end-effector pose into the current scene:
\begin{equation}
\hat H_k(s)=\Delta T_k H^D_k(s),\qquad H^D_k(s)\in SE(3),
\label{eq:supp_rigid_transform}
\end{equation}
where $s$ indexes the reference segment and $\Delta T_k$ depends on available geometric estimates. Different stages may use different transforms. Interpolation connects adapted intervals to one another and to the measured robot state. Intermediate waypoints and temporal resampling adjust continuity and speed, while local approach, withdrawal, grasp, or release corrections address the current interaction. These operations preserve useful reference structure; they do not constitute a globally or dynamically optimal trajectory planner.

\subsection{Execution Checks, Receipts, and Budget Accounting}
\label{sec:supp_checks}
Before submission, the agent assesses logical readiness, and the adapter checks action-data validity and requested length against the remaining execution budget. End-effector targets require a valid inverse-kinematics solution. During execution, each low-level command is checked against the latest measured joint configuration for joint limits and permitted stepwise joint changes. Thus, acceptance of a candidate segment does not bypass checks on its constituent commands.

A rejected command is withheld and may trigger local inverse-kinematics repair or subdivision. Replacement commands undergo the same checks. Execution stops when an admissible continuation cannot be obtained. The receipt records actual execution, including executed steps, command completion, and kinematic anomalies. Remaining budget is updated from actual executed steps, including repair steps, rather than assuming that the entire requested segment ran. Limits and thresholds are supplied by the task or robot adapter; feedback changes the candidate motion without relaxing those thresholds. These guards check specific kinematic and budget conditions, rather than providing complete collision, dynamics, or contact-safety verification.

Fresh observations and receipts serve different purposes. Images support assessment of grasping, support, contact, and placement, while receipts describe command execution. Neither a command's completion nor its lack of reported errors establishes the intended object relation. Final simulation success and Score come from the native evaluator, separately from the agent's intermediate completion judgments. Physical completion images document the intended real-world outcome; the reported physical trials do not provide per-slice error or contact-force measurements.

\subsection{Verification and State-Preserving Recovery}
\label{sec:supp_recovery}
After an interval, the agent compares fresh evidence with $Q_k$. Supported completion permits progression, insufficient evidence prompts additional observation, and an observed deviation invokes recovery. These are semantic workflow decisions, not outputs of a unified validated classifier across all tasks. Feedback operates between segments rather than at a guaranteed visual-servo frequency.

Recovery retains the actual environment state, completed actions, and execution records. The current observation and attempted motion form failure context $\mathrm{ICL}_{\mathrm{Fail},j}$, which informs a local correction. For example, an object that remains attached after gripper opening calls for supported withdrawal and another observation before release can be accepted. Other corrections include relocalization, retreat, re-approach, regrasping, and transport-parameter adjustment. The next candidate is constructed from the current state and checked under the remaining budget. Recovery neither assumes restoration of the pre-failure scene nor reverses physical actions automatically.

\subsection{External Resource Revision and Behavioral Reuse}
\label{sec:supp_reuse}
Equation~\eqref{eq:context-consolidation} combines operation context, failure/recovery context, and evidence $E_j$ to revise reusable resources. Operation context retains useful task relations and motion settings; failure context records the conditions of a deviation and the attempted repair. If no failure occurred, this component can be empty. A successful episode does not validate every intermediate adjustment. Unsupported diagnoses remain uncertain, and terminal failures remain available for analysis.

External Skill Memory contains logical rules and applicability conditions, parameterized stage settings, executable motion tools, and supporting observations, action records, receipts, and outcomes. Revisions may change a rule's applicability, a gripper target, transport timing, or a tool routine. Files with version information and code snapshots support inspection and restoration of resources. Resource maintenance also incorporates predefined task knowledge and human corrections; it is not assumed to be fully autonomous.

At the next episode, current instructions and observations are combined with applicable retained corrections, and an existing relevant demonstration can be reused. Logical conditions determine whether a correction is relevant, while the adapter reassesses the resulting commands in the current scene. Persistence alone does not demonstrate behavioral reuse: evidence must connect an earlier deviation to a resource change, a later parameter or tool call, and its execution outcome. For instance, revised gripper or temporal-interpolation settings support adoption only if their updated values enter later executed commands. Changing scenes and concurrent adjustments prevent attributing an independent causal gain without a controlled frozen-resource comparison. The recurrence therefore describes repeated interaction through revised external resources, without claiming monotonic improvement or autonomous optimization of the revision procedure.

\section{Complete Results on the 42-Task Suite}
\label{sec:supp_results}
Tables~\ref{tab:supp_tasks_a} and~\ref{tab:supp_tasks_b} report all 42 tasks used in the main comparison, excluding DLC tasks. Each task contributes ten completed scored episodes, for 420 episodes in total. Success counts use native terminal success decisions; SR is the fraction of successful episodes, and Score is the mean native score on a 0--100 scale. Failures retain their native progress scores, so Score and SR need not coincide.

The five capability categories contain 12 generalization, eight precision, eight long-horizon, six memory, and eight open-ended tasks. Within each category, task-level SR and Score are averaged equally. The final results then average the five category means equally, yielding \textbf{80.33\% SR and 83.88 Score}, consistent with Table~\ref{tab:main_tasks}. Calculations use unrounded values before displaying two decimal places; the final row is a category mean rather than the pooled success fraction across all episodes.

The selected historical batches include RGB and RGB-D observations and differing scene, seed, and online resource configurations. They comprise completed scored episodes, including replacement attempts following interruptions, rather than 420 uninterrupted first attempts. Insert-tubes uses its RGB-only batch; number arrangement uses the selected seed-0 batch. All task-level results here retain the native evaluation criterion.

\setcounter{table}{0}
\renewcommand{\thetable}{S\arabic{table}}
\begin{table}[H]
\caption{Complete task-level results: generalization and precision. Success counts are out of ten scored episodes per task.}
\label{tab:supp_tasks_a}
\centering
\fontsize{8}{10}\selectfont
\setlength{\tabcolsep}{3pt}
\begin{tabular}{@{}p{.52\columnwidth}rrr@{}}
\toprule
Task & Success & SR (\%) & Score \\
\midrule
\multicolumn{4}{@{}l}{\textbf{Generalization}} \\[2pt]
Stack bowls & 10/10 & 100.00 & 100.00 \\
Push T & 4/10 & 40.00 & 40.00 \\
Pack objects into box & 3/10 & 30.00 & 48.50 \\
Fold clothes & 9/10 & 90.00 & 92.00 \\
Hang mugs & 2/10 & 20.00 & 43.00 \\
Sweep blocks & 2/10 & 20.00 & 20.00 \\
Pour liquid into cup & 9/10 & 90.00 & 90.00 \\
Make toast & 3/10 & 30.00 & 35.00 \\
Arrange largest number & 10/10 & 100.00 & 100.00 \\
Sort nesting dolls by size & 4/10 & 40.00 & 40.00 \\
Store laptop and headphones & 7/10 & 70.00 & 88.00 \\
Stack blocks & 10/10 & 100.00 & 100.00 \\
\midrule
\multicolumn{4}{@{}l}{\textbf{Precision}} \\[2pt]
Fasten screws & 10/10 & 100.00 & 100.00 \\
Plug in charger & 10/10 & 100.00 & 100.00 \\
Insert tubes & 10/10 & 100.00 & 100.00 \\
Pour balls into vase & 9/10 & 90.00 & 90.00 \\
Play xylophone & 10/10 & 100.00 & 100.00 \\
Deposit coin & 10/10 & 100.00 & 100.00 \\
Insert key & 8/10 & 80.00 & 83.00 \\
Build tower & 9/10 & 90.00 & 93.00 \\
\bottomrule
\end{tabular}

\end{table}

\begin{table}[H]
\caption{Complete task-level results: long-horizon manipulation, memory, and open-ended instruction following. Success counts are out of ten scored episodes per task.}
\label{tab:supp_tasks_b}
\centering
\fontsize{8}{10}\selectfont
\setlength{\tabcolsep}{3pt}
\begin{tabular}{@{}p{.52\columnwidth}rrr@{}}
\toprule
Task & Success & SR (\%) & Score \\
\midrule
\multicolumn{4}{@{}l}{\textbf{Long-horizon}} \\[2pt]
Fill pen holder & 10/10 & 100.00 & 100.00 \\
Classify objects & 10/10 & 100.00 & 100.00 \\
Put bottles into dustbin & 9/10 & 90.00 & 94.00 \\
Play tic-tac-toe & 10/10 & 100.00 & 100.00 \\
Fill egg holder & 2/10 & 20.00 & 46.50 \\
Organize table & 6/10 & 60.00 & 87.50 \\
Make kong & 9/10 & 90.00 & 90.00 \\
Play stacking toy & 9/10 & 90.00 & 96.00 \\
\midrule
\multicolumn{4}{@{}l}{\textbf{Memory}} \\[2pt]
Cover blocks & 10/10 & 100.00 & 100.00 \\
Match and pick from conveyor & 8/10 & 80.00 & 80.00 \\
Swap blocks & 10/10 & 100.00 & 100.00 \\
Swap T & 10/10 & 100.00 & 100.00 \\
Press by number & 10/10 & 100.00 & 100.00 \\
Imitate sorting sequence & 8/10 & 80.00 & 90.00 \\
\midrule
\multicolumn{4}{@{}l}{\textbf{Open-ended}} \\[2pt]
Align blocks & 10/10 & 100.00 & 100.00 \\
General pickup & 9/10 & 90.00 & 90.00 \\
Solve equation & 10/10 & 100.00 & 100.00 \\
Stack blocks by language & 8/10 & 80.00 & 84.00 \\
Classify objects by language & 10/10 & 100.00 & 100.00 \\
Pick from conveyor by image & 1/10 & 10.00 & 10.00 \\
Store tools in toolbox & 0/10 & 0.00 & 10.00 \\
Pour by language & 9/10 & 90.00 & 90.00 \\
\bottomrule
\end{tabular}

\end{table}

\begin{table}[H]
\caption{Category-level results and the final equal-category aggregate.}
\label{tab:supp_category_results}
\centering
\fontsize{8}{10}\selectfont
\setlength{\tabcolsep}{3pt}
\begin{tabular}{@{}lrrr@{}}
\toprule
Category & Tasks & SR (\%) & Score \\
\midrule
Generalization & 12 & 60.83 & 66.38 \\
Precision & 8 & 95.00 & 95.75 \\
Long-horizon & 8 & 81.25 & 89.25 \\
Memory & 6 & 93.33 & 95.00 \\
Open-ended & 8 & 71.25 & 73.00 \\
\midrule
\textbf{Five-category mean} & 42 & \textbf{80.33} & \textbf{83.88} \\
\bottomrule
\end{tabular}

\end{table}

These results show substantial variation across tasks. Eighteen tasks achieve ten successes, while tool storage has no successful completion and image-conditioned conveyor picking and ball pouring succeed once and nine times, respectively. Partial progress also differs from completion: table organization scores 87.50 with 60\% SR, while packing scores 48.50 with 30\% SR. These observations identify tasks for further failure analysis without attributing a specific failure mechanism from aggregate scores alone.

\end{document}